\pdfoutput=1
\documentclass{article}
\usepackage[T1]{fontenc}
\usepackage{microtype,graphicx,booktabs}
\usepackage{hyperref}
\usepackage[preprint]{discvln}
\hypersetup{pdfsubject={}, pdfauthor={Liang Su, Zining Wang, Xinhua Lai, Jungang Xu}, pdftitle={DiscVLN: Discriminative Multi-Trajectory Joint Decision-Making for Continuous Vision-and-Language Navigation}}
\usepackage{amsmath,amssymb}
\icmltitlerunning{DiscVLN: Discriminative Multi-Trajectory Joint Decision-Making for Continuous VLN}
\begin{document}
\twocolumn[
\icmltitle{DiscVLN: Discriminative Multi-Trajectory Joint Decision-Making for Continuous Vision-and-Language Navigation}
\begin{icmlauthorlist}
\icmlauthor{Liang Su}{ucas}
\icmlauthor{Zining Wang}{ucas}
\icmlauthor{Xinhua Lai}{ucas}
\icmlauthor{Jungang Xu}{ucas}
\end{icmlauthorlist}
\icmlaffiliation{ucas}{Hangzhou Institute for Advanced Study, University of the Chinese Academy of Sciences, Hangzhou, China}
\icmlcorrespondingauthor{Jungang Xu}{xujg@ucas.ac.cn}
\icmlkeywords{vision-and-language navigation, discriminative decision models, multi-trajectory action chunks, reinforcement learning}
\vskip 0.3in
]
\printAffiliationsAndNotice{}

\begin{abstract}
Most continuous vision-and-language navigation (VLN-CE) methods cast control as autoregressive text generation, decoding a single action sequence token by token. This single-path paradigm not only incurs sequential decoding latency, but also discards directional consensus and backup continuations across closely related candidate trajectories. However, distinct candidate action sequences often share the same initial moves before diverging in later steps; retaining only one sequence ignores the support of other candidates for the current move and limits the agent's ability to adapt when locally obstructed. Motivated by this observation, we propose \textbf{DiscVLN}, a discriminative multi-trajectory joint decision-making framework built on a multimodal decision model. Instantiated on the 2.21B-parameter \texttt{d3-nano} backbone, DiscVLN takes a single-turn instruction, a fixed budget of uniformly sampled historical RGB views, and the current observation, and reuses the native option readout to score all 121 valid action chunks in a single forward pass, summing shared-prefix probabilities to unify training supervision and execution-time switching. After supervised imitation (SFT) and online DAgger fine-tuning on R2R-CE and RxR-CE, we further introduce \textbf{Cache-Portfolio Policy Optimization (CPPO)}, an online reinforcement learning algorithm that optimizes ordered trajectory portfolios in closed loop. On the R2R-CE and English RxR-CE unseen validation splits, DiscVLN achieves \textbf{55.8\%} and \textbf{52.6\%} success rate, respectively. Holding model weights fixed, expanding cache capacity from 1 to 4 improves success rate by \textbf{+1.0} and \textbf{+0.5} percentage points on the two benchmarks, confirming the direct benefit of multi-trajectory joint decision-making over single-path execution.
\end{abstract}

\section{Introduction}
Multimodal large language models (MLLMs) have become the prevailing backbone for continuous vision-and-language navigation (VLN-CE) \citep{vlnce,navid,uninavid,stream,janus}. Existing methods typically condition on egocentric visual observations and natural-language instructions, using a language decoder to autoregressively generate text describing future multi-step actions \citep{uninavid,stream,simple} for a low-level controller to execute. Although fine-tuned models can produce a plausible path, this single-path autoregressive paradigm carries two inherent limitations. First, standard single-sequence decoding binds multi-step control to a single greedy or sampled text chain, neither aggregating directional support across similar candidate trajectories nor retaining backup branches: once a downstream step is blocked by an obstacle, the controller must abort execution and re-query the model from scratch. Second, planning one exact route in place diverges from everyday human wayfinding: rather than finalizing a full route at the starting point, people maintain an overall grasp of several short-horizon feasible moves, step in the direction with stronger consensus, and switch naturally to a nearby branch when obstructed.

To overcome these limitations, we build our continuous VLN policy on a multimodal decision model \citep{d3}. As a non-generative cross-modal classifier designed for option discrimination, a multimodal decision model preserves the scene perception and long-instruction understanding of MLLMs while replacing free-form text generation with a normalized probability distribution over a fixed option set in one forward pass. This property provides a natural foundation for multi-trajectory navigation: by defining all valid short-horizon multi-step action chunks as candidate options, a single forward pass yields the joint distribution over the entire short-horizon trajectory space. Exploiting shared action prefixes turns these flat option probabilities into multi-trajectory joint decision-making: summing probabilities over trajectories that share a prefix aggregates directional consensus across similar paths, while retaining high-scoring branches compatible with the executed prefix enables instant switching upon obstruction without re-querying the model.

Following this principle, we introduce \textbf{DiscVLN}, a compact discriminative multi-trajectory navigation framework instantiated on the 2.21B-parameter \texttt{d3-nano} decision backbone \citep{d3} that jointly scores 121 valid action chunks in one forward pass. During training, the model first undergoes supervised imitation (SFT) and online DAgger fine-tuning on R2R-CE and RxR-CE with hierarchical prefix supervision, and is then optimized online with our Cache-Portfolio Policy Optimization (CPPO) algorithm to align reinforcement learning directly with closed-loop execution over ordered candidate caches. On the R2R-CE and English RxR-CE unseen validation splits, DiscVLN achieves 55.8\% and 52.6\% success rate, outperforming the pre-RL SimpleVLN checkpoint (Qwen2.5-VL, 3B) \citep{simple} by 4.2 and 2.3 percentage points, respectively.

\begin{figure*}[t]
\centering
\includegraphics[width=\textwidth]{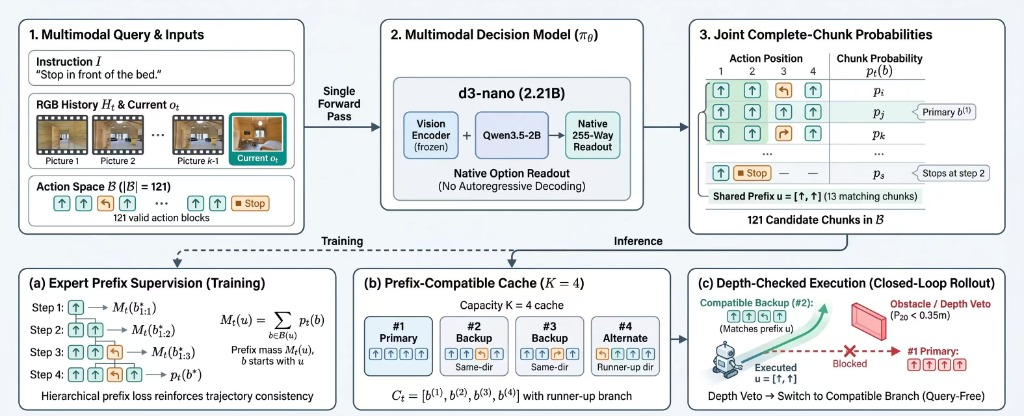}
\caption{DiscVLN scores 121 action chunks in one forward pass from the instruction, RGB history, and current view. (a) Training sums the probabilities of chunks that share an expert prefix. (b) The controller retains the primary plan and backup branches in a prefix-compatible cache ($K=4$). (c) When depth blocks the next motion, the controller switches to a feasible branch that shares the executed prefix.}
\label{fig:prefix}
\end{figure*}

Our main contributions are as follows:
\begin{enumerate}
\item We propose \textbf{DiscVLN}, formulating short-horizon action prediction in continuous VLN as a discriminative problem over a finite action-chunk library so that the model estimates the joint distribution over complete action chunks in a single forward pass.
\item We introduce hierarchical prefix supervision and prefix-compatible caching: the former constructs training supervision from shared prefixes across candidate chunks, while the latter allows the controller to reuse cached branches when execution is obstructed.
\item We propose \textbf{CPPO}, an online policy optimization method for ordered candidate portfolios, and evaluate its navigation accuracy, candidate switching behavior, and inference efficiency on R2R-CE and English RxR-CE.
\end{enumerate}

\section{Related Work}
\paragraph{Vision-and-language navigation.}
Vision-and-language navigation (VLN) requires an agent to follow natural-language instructions grounded in egocentric visual observations \citep{r2r,rxr}. Early VLN abstracted environments into predefined discrete navigation graphs where control reduced to node hopping, whereas VLN-CE removes the navigation-graph assumption and requires executing low-level motion primitives in continuous 3D space \citep{vlnce}, placing stronger demands on multi-step coherence and local obstacle avoidance.

\paragraph{MLLMs for VLN.}
Recent studies adapt MLLMs to predict continuous navigation actions from visual history and instructions, strengthening long-horizon spatiotemporal modeling via unified video-to-action VLA interfaces \citep{navid,uninavid,navila}, streaming key-value caches and dual implicit spatial memories \citep{stream,janus}, or inverse-dynamics trajectory augmentation \citep{navida}. Other works explore reinforcement learning post-training and compact input formulations, including multi-turn RL for active exploration \citep{activevln} and bounded single-turn action-chunk prediction trained with progressive SFT--DAgger--RL pipelines \citep{simple}. These methods typically pass a single action sequence to the controller as the execution plan; even when multiple trajectories are sampled during training, retaining multiple candidate plans per decision and exploiting their prefix relationships during execution remains underexplored. By contrast, DiscVLN employs a non-generative multimodal decision backbone to output the joint distribution over more than a hundred short-horizon candidate trajectories in one forward pass, and optimizes multi-trajectory cache portfolios online via CPPO.

\paragraph{Discriminative and parallel action scoring.}
To avoid token-by-token autoregressive latency, prior work has explored discriminative selection and parallel scoring. Single-step discriminative methods compress mid-level actions into single tokens \citep{mem} or pair action-centric visual compression with discriminative memory retrieval \citep{navjev}, but single-step granularity offers neither multi-step lookahead nor backup branches when blocked. Multi-step parallel methods predict primitive distributions independently across future time steps \citep{navdecision} or score prefix trees in parallel on an autoregressive policy \citep{flash}. Yet independent per-step prediction ignores inter-step transitions and termination constraints and cannot directly represent joint trajectory probabilities, while prefix-tree scoring still depends on a generative backbone and tree expansion. Existing parallel prediction methods thus focus on per-step action distributions or tree-accelerated generative decoding, whereas our work models complete action-chunk probabilities directly and exploits shared prefix structure across both training and execution.

\section{Method}
\textbf{DiscVLN} formulates continuous vision-and-language navigation as single-pass multi-trajectory discrimination over a finite library of executable action chunks (Figure~\ref{fig:prefix}). At each decision, the policy takes only the natural-language instruction and a fixed budget of egocentric RGB observations; it reuses the native option readout of a multimodal decision backbone to output the joint probability distribution over 121 valid multi-step action chunks in one forward pass, summing shared-prefix probabilities for hierarchical training supervision. During closed-loop execution, the controller aggregates prefix probabilities to select the dominant direction and build a prefix-compatible candidate cache, switching immediately to a feasible backup branch whenever current-frame local depth checking vetoes a forward move. Building on SFT and online DAgger fine-tuning, we introduce Cache-Portfolio Policy Optimization (CPPO) to optimize closed-loop episode performance over ordered candidate caches.

\subsection{Task Formulation}
\label{sec:task}
In continuous vision-and-language navigation (VLN-CE), an agent navigates a continuous 3D indoor environment conditioned on a natural-language instruction $I$ and egocentric visual observations. The low-level action space comprises three motion primitives $\mathcal{U}=\{F, L, R\}$ (move forward 0.25\,m, turn left $15^\circ$, turn right $15^\circ$) and a stop action $S$. An episode succeeds when the agent explicitly executes $S$ within 3\,m geodesic distance of the goal before exhausting its step budget.

To keep context cost bounded over long trajectories, DiscVLN maintains no multi-turn dialogue history and instead constructs an independent fixed-budget single-turn input at each call. Because one decision may execute multiple primitives, at decision $t$ after $k_t$ accumulated primitive steps, we uniformly sample up to eight RGB frames from historical steps $0,\ldots,k_t-1$ to form the visual history $H_t$ (retaining all available frames when $k_t < 8$, with $H_0 = \emptyset$ at $k_0 = 0$), combining it with the original instruction $I$ and current RGB observation $o_t$ into $x_t = (I, H_t, o_t)$. Images are ordered chronologically with their corresponding primitive step indices, without providing explicit historical action sequences. The policy network scores candidate chunks solely from egocentric RGB input $x_t$, while the current local depth image is used exclusively by the low-level executor for obstacle clearance checking.

\subsection{Action-Chunk Readout and Prefix Supervision}
\label{sec:chunk}
\paragraph{Action-chunk library.}
Over a four-step planning horizon, we exclude invalid sequences that place any motion primitive after a stop action $S$, assembling all valid short-horizon candidate trajectories into a closed chunk library:
\begin{equation}
\mathcal{B} = \mathcal{U}^4 \cup \bigcup_{j=0}^{3} \{uS : u \in \mathcal{U}^j\},
\label{eq:library}
\end{equation}
where $\mathcal{U}^4$ contains $3^4 = 81$ four-step motion chunks and the union contains $\sum_{j=0}^{3} 3^j = 40$ terminal chunks ending in stop ($j=0$ yields immediate stop $S$), totaling 121 valid options. In the prompt template, each compact action string is paired with comma-separated English primitive glosses (e.g., \texttt{FFLS: forward, forward, left, stop}) to align with the language backbone's pretrained lexical priors and mapped to the first 121 letter option codes \texttt{A}--\texttt{DW}.

\paragraph{Action-chunk probability distribution.}
The \texttt{d3-nano} backbone (based on \texttt{Qwen/Qwen3.5-2B}, 2.21B parameters) \citep{d3} ships with a native 255-way option-code readout head. At decision $t$, we assign each chunk $b \in \mathcal{B}$ a unique option code $c_t(b) \in \{\texttt{A},\ldots,\texttt{DW}\}$ (corresponding to the first 121 readout indices) and enumerate code--chunk pairs in the prompt. Letting $h_t$ denote the hidden state at the final valid token of input $x_t$ and $w_c$ the weight vector for option code $c$ in the native readout head, a single forward pass produces a normalized categorical distribution directly representing the joint probability over all 121 multi-step action sequences:
\begin{equation}
p_t(b) = \frac{\exp(w_{c_t(b)}^\top h_t)}{\sum_{b'\in\mathcal{B}} \exp(w_{c_t(b')}^\top h_t)}.
\label{eq:readout}
\end{equation}
To eliminate option-position bias, training uses a deterministic per-sample seed to permute the prompt enumeration and code mapping $c_t(\cdot)$ jointly, mapping readout probabilities back to canonical chunk indices before loss computation; evaluation uses the fixed canonical order.

\paragraph{Hierarchical prefix supervision.}
Let $\mathcal{B}(u) \subseteq \mathcal{B}$ denote the set of all valid chunks beginning with prefix $u$. Summing probabilities over $\mathcal{B}(u)$ yields the exact prefix probability $M_t(u) = \sum_{b \in \mathcal{B}(u)} p_t(b)$. Given an expert target chunk $b^\star$ of length $m \in \{1,\ldots,4\}$ (with $j$-step prefix $b^\star_{1:j}$), let $\alpha_1 \ge \alpha_2 \ge \alpha_3 \ge 0$ be non-increasing prefix weights satisfying $\sum_{j=1}^{3}\alpha_j < 1$, and let $r_m = 1 - \sum_{j=1}^{m-1}\alpha_j$ be the exact-match remainder weight. The per-decision training loss is
\begin{equation}
\mathcal{L}_t = -\sum_{j=1}^{m-1}\alpha_j \log M_t(b^\star_{1:j}) - r_m \log p_t(b^\star).
\label{eq:loss}
\end{equation}
When the expert target is immediate stop $S$ ($m=1$), Eq.~\eqref{eq:loss} reduces to exact-match cross-entropy. For $m > 1$, standard action-chunk cross-entropy treats only the exact expert chunk as correct without distinguishing prefix similarity among other candidates. Hierarchical prefix supervision increases the total probability mass of candidate sets sharing prefixes with the expert while retaining the exact-match cross-entropy term. Each non-expert chunk participates only at its matching prefix levels, and the exact-match term further separates candidates that share a prefix but differ in later moves, allowing the model to learn local move consistency while preserving full-sequence supervision. During supervised training, we freeze the visual encoder and jointly train LoRA adapters \citep{lora} on the language backbone together with the native readout head via SFT followed by online DAgger fine-tuning.

\subsection{Prefix-Compatible Caching and Closed-Loop Execution}
\label{sec:exec}
\paragraph{Primary plan selection and candidate cache.}
Given the 121-class distribution $p_t$ from one forward pass, the executor first checks the single-step immediate-stop probability $p_t(S) \ge \theta_S$; if not triggered, it applies first-action prior reweighting to smooth forward-versus-turn frequency bias, yielding $\widetilde{p}_t$ and prefix probabilities $\widetilde{M}_t(u) = \sum_{b \in \mathcal{B}(u)} \widetilde{p}_t(b)$. The controller picks the first motion $a \in \mathcal{U}$ maximizing $\widetilde{M}_t(a)$ and extends greedily via $\widetilde{M}_t(ua)$ (until reaching $S$ or four steps) to obtain the primary plan $b^{(1)}$. From the same reweighted distribution, it constructs a ranked cache $\mathcal{C}_t = [b^{(1)}, b^{(2)}, b^{(3)}, b^{(4)}]$ ($K=4$) holding $b^{(1)}$, up to two high-scoring variant branches sharing the same first motion, and one backup plan from the runner-up first direction. Candidates sharing the primary first move support mid-chunk branch switching, while the alternate-direction candidate handles cases where the first move is infeasible.

\paragraph{Prefix-compatible candidate switching.}
Algorithm~\ref{alg:exec} summarizes closed-loop execution. The controller tracks the motion prefix $u$ successfully executed since the last model call (initially $\emptyset$) and executes at most $E=4$ motion primitives per decision. Before each step, it filters cached candidates compatible with $u$ that still have remaining moves, $\{b \in \mathcal{C}_t \cap \mathcal{B}(u) : |b| > |u|\}$, and scans them in priority order for their next primitive $a = b_{|u|+1}$. The executor checks candidate feasibility against the current depth observation: in-place turns ($L/R$) must pass depth-observation validity, while forward moves ($F$) must additionally satisfy local clearance requirements. When a candidate is infeasible, the controller scans the remaining compatible cached branches in order. Successful moves update $u \leftarrow ua$; collisions or execution failures trigger collision recovery followed by a fresh model call. When no compatible feasible candidate remains, if $|u| > 0$ (the observation has advanced) the controller breaks out to re-query the policy; if $|u| = 0$ (no move has been executed and no feasible backup exists), because safety constraints forbid blind forward movement without external turning heuristics, re-querying the unchanged observation would loop indefinitely, so the episode terminates (Table~\ref{tab:ablate}). Reaching the $E=4$ cap likewise refreshes the model.

\begin{algorithm}[t]
\caption{Prefix-Compatible Cached Execution ($K=4, E=4$)}
\label{alg:exec}
\begin{algorithmic}[1]
\STATE {\bfseries Input:} Policy $\pi_\theta$, instruction $I$, cache capacity $K$, execution cap $E$, stop threshold $\theta_S$
\WHILE{episode not terminated {\bfseries and} step budget remains}
  \STATE Update $o_t$ and $H_t$; compute $p_t \leftarrow \pi_\theta(I, H_t, o_t)$
  \IF{$p_t(S) \ge \theta_S$}
    \STATE Execute $S$ and {\bfseries return}
  \ENDIF
  \STATE Build ranked cache $\mathcal{C}_t$ ($|\mathcal{C}_t| \le K$) from reweighted prefix probabilities $\widetilde{M}_t$
  \STATE Initialize executed prefix $u \leftarrow \emptyset$
  \WHILE{$|u| < E$ {\bfseries and} step budget remains}
    \STATE $\mathcal{C}_{\text{compat}} \leftarrow [b \in \mathcal{C}_t : b \in \mathcal{B}(u), |b| > |u|]$
    \STATE Scan next primitive $a = b_{|u|+1}$ in order for the first feasible motion primitive
    \IF{$S$ is encountered before a feasible motion}
      \STATE {\bfseries break} to re-query policy
    \ENDIF
    \IF{no feasible motion primitive found}
      \IF{$|u| = 0$}
        \STATE Terminate episode and {\bfseries return}
      \ELSE
        \STATE {\bfseries break}
      \ENDIF
    \ENDIF
    \STATE Execute $a$ and read execution feedback
    \IF{collision {\bfseries or} execution failure}
      \STATE Run collision recovery and {\bfseries break}
    \ENDIF
    \STATE $u \leftarrow ua$
  \ENDWHILE
\ENDWHILE
\end{algorithmic}
\end{algorithm}

\subsection{Online Cache-Portfolio Policy Optimization (CPPO)}
\label{sec:cppo}
SFT and online DAgger fit single-decision expert labels rather than optimizing closed-loop multi-candidate switching and episode-level success. We therefore propose \textbf{Cache-Portfolio Policy Optimization (CPPO)}, treating ordered action-chunk portfolios as the reinforcement learning decision variable and updating the policy from their closed-loop execution outcomes. During training, we sample portfolios without replacement to explore candidate combinations; at evaluation, we use the deterministic cache construction rule to ensure first-action diversity.

\paragraph{Ordered Plackett--Luce portfolio sampling.}
During online rollouts, rather than sampling a single chunk at decision $t$, CPPO draws an ordered portfolio $\mathcal{C}_t = (b_1, \ldots, b_K)$ ($K=4$) without replacement from the 121 raw readout logits $s_\theta(b) = w_{c_t(b)}^\top h_t$ under the Plackett--Luce model:
\begin{equation}
\log \pi_\theta(\mathcal{C}_t \mid x_t) = \sum_{j=1}^{K} \log \frac{\exp(s_\theta(b_j))}{\sum_{b' \in \mathcal{B} \setminus \{b_1,\dots,b_{j-1}\}} \exp(s_\theta(b'))}.
\label{eq:pl}
\end{equation}
The sampled $\mathcal{C}_t$ is passed into Algorithm~\ref{alg:exec} as the ordered candidate cache, coupling policy gradient updates to both primary selection and backup ranking. Unlike the deterministic first-action-stratified cache used at inference (Section~\ref{sec:exec}), training uses unconstrained Plackett--Luce portfolio sampling to explore candidate rankings broadly, paired with a backup-slot rescue loss $\mathcal{L}_{\text{rescue},t}$ that explicitly rewards feasible slots 2--4 when the primary plan is blocked.

\paragraph{Counterfactual advantage estimation and KL regularization.}
Each executed decision receives actual geodesic progress between its start and end poses together with episode completion feedback. Because each environment interaction observes only the outcome of the executed action, judging how other candidate chunks would perform from the same state is difficult. During training, we therefore save the agent's current pose and roll out a compact set of candidate chunks in the simulator physics engine, comparing their resulting goal distances, collisions, and stop positions to estimate their relative value from the same initial state. This kinematic evaluation requires no visual rendering and is strictly training-only. In addition, to constrain drift from the supervised policy during online updates, we compute the KL divergence over the 121-chunk categorical distribution directly as an exact finite sum:
\begin{equation}
\begin{aligned}
&D_{\text{KL}}\!\left(\pi_{\text{ref}}(\cdot \mid x_t)\,\|\,\pi_\theta(\cdot \mid x_t)\right) \\
&\qquad = \sum_{b \in \mathcal{B}} \pi_{\text{ref}}(b \mid x_t) \log \frac{\pi_{\text{ref}}(b \mid x_t)}{\pi_\theta(b \mid x_t)}.
\end{aligned}
\label{eq:kl}
\end{equation}
CPPO uses clipped policy updates and regularizes the action-chunk distribution against the frozen reference policy.

\section{Experiments}
\subsection{Experimental Setup and Implementation Details}
\label{sec:setup}
\paragraph{Benchmarks and metrics.}
We conduct closed-loop evaluation in Habitat \citep{habitat} on Matterport3D indoor scenes \citep{mp3d} across the complete unseen validation splits (\texttt{val-unseen}) of R2R-CE (1,839 episodes) and English RxR-CE (3,669 episodes) \citep{r2r,rxr,vlnce}. Following standard VLN-CE protocols, we report Success Rate (SR) and Success weighted by Path Length (SPL) on a 0--100 scale and Navigation Error (NE) in meters on both benchmarks, together with Oracle Success Rate (OS) on R2R-CE and normalized Dynamic Time Warping (nDTW) on RxR-CE.

\paragraph{Implementation details.}
We instantiate DiscVLN on the 2.21B-parameter \texttt{d3-nano} backbone \citep{d3}, freezing the visual encoder while fine-tuning LoRA adapters \citep{lora} (rank 32, scaling 64) on the language backbone jointly with the native 255-way option readout head (global batch size 64). All training and evaluation run on $4 \times \text{NVIDIA RTX 4090}$ GPUs in three progressive stages: (1) \textbf{Expert imitation (SFT)} for 2,800 updates (179,200 sample steps) on mixed R2R-CE and RxR-CE training data; (2) \textbf{Online DAgger fine-tuning} across two rounds of policy-visited expert rollouts (160,000 and 192,000 sample steps); and (3) \textbf{Online CPPO reinforcement learning} for 200 online rounds (3,200 trajectories, 400 optimizer updates, closed-form KL coefficient $\beta = 0.01$). Closed-loop inference defaults to $K=4, E=4$. We evaluate two models: the supervised checkpoint (SFT + DAgger) and the final model, which merges that checkpoint with CPPO checkpoints from rounds 100 and 200.

\subsection{Main Results and Comparison with Prior Methods}
\label{sec:main_results}
\paragraph{Parameter efficiency against autoregressive MLLM baselines.}
As shown in Table~\ref{tab:benchmark}, using a 2.21B-parameter model and single-pass discriminative readout, \textbf{DiscVLN (final)} achieves \textbf{55.8\% SR / 50.6 SPL (4.95\,m NE)} on R2R-CE and \textbf{52.6\% SR / 44.2 SPL / 59.8 nDTW (5.93\,m NE)} on RxR-CE. Compared with the reported pre-RL checkpoint of SimpleVLN (Qwen2.5-VL, 3B) \citep{simple}, DiscVLN achieves 4.2 and 2.3 percentage points higher SR on R2R-CE and English RxR-CE, respectively. This comparison reflects overall system performance under different training configurations. The corresponding SPL differences are 5.7 and 2.2 points. DiscVLN also achieves higher SR and SPL than ActiveVLN (3B) \citep{activevln} on both benchmarks. Compared with 7B models, DiscVLN surpasses NaVid \citep{navid}, Uni-NaVid \citep{uninavid}, and NaVILA \citep{navila} on both benchmarks, approaches 7B StreamVLN \citep{stream} in SR without streaming KV caches or token-by-token decoding, and achieves lower navigation error on both splits (4.95\,m vs.\ 4.98\,m on R2R-CE; 5.93\,m vs.\ StreamVLN's 6.22\,m and JanusVLN's \citep{janus} 6.06\,m on RxR-CE). While NaVIDA (3B) \citep{navida} with inverse-dynamics augmentation and JanusVLN (7B) \citep{janus} with dual implicit spatial memory attain higher absolute SR, DiscVLN exhibits strong parameter efficiency within a compact discriminative architecture requiring neither synthetic trajectory augmentation nor explicit spatial memory.

\paragraph{Closed-loop performance and failure modes.}
Compared with the supervised baseline DiscVLN (SFT + DAgger) under the identical $K=4, E=4$ executor, the final model improves SR by \textbf{+7.2 pp} on R2R-CE and \textbf{+6.9 pp} on RxR-CE, while cutting the pooled forward collision rate (FCR) from 7.53\% to \textbf{5.49\%} and reducing average model calls per episode from 38.4 to \textbf{31.3}. Failure-mode decomposition points to the likely source of these gains: on R2R-CE, OS rises from 61.0\% to 61.8\%, whereas the arrival-to-success conversion ratio (SR/OS) increases from \textbf{79.8\% to 90.3\%}. Specifically, near-goal stopping failures ($\text{OS}=1, \text{SR}=0$) drop by \textbf{51.5\%} (from 227 to 110 episodes) and 400-step timeouts fall by \textbf{61.9\%} (from 176 to 67 episodes). On RxR-CE, near-goal stopping failures and timeouts likewise drop by \textbf{37.3\%} (437 $\to$ 274) and \textbf{30.3\%} (600 $\to$ 418), raising SR/OS from 79.3\% to 87.6\%. These comparisons do not isolate the contributions of CPPO, individual auxiliary losses, or checkpoint merging.

\begin{table*}[t]
\centering
\caption{Comparison with representative egocentric, end-to-end VLN-CE methods on the full R2R-CE (1,839 episodes) and English RxR-CE (3,669 episodes) \texttt{val-unseen} splits (external baselines compiled from Table~1 of \citet{simple}, excluding external multi-stage agentic planners). NE is in meters; OS, SR, SPL, and nDTW are on a 0--100 scale.}
\label{tab:benchmark}
\footnotesize\setlength{\tabcolsep}{2pt}
\begin{tabular*}{\textwidth}{@{\extracolsep{\fill}}lccc rrrr rrrr@{}}
\toprule
Method & Venue & Size & Obs. & \multicolumn{4}{c}{R2R-CE val-unseen} & \multicolumn{4}{c}{RxR-CE val-unseen}\\
\cmidrule(lr){5-8}\cmidrule(l){9-12}
& & & & NE$\downarrow$ & OS$\uparrow$ & SR$\uparrow$ & SPL$\uparrow$ & NE$\downarrow$ & SR$\uparrow$ & SPL$\uparrow$ & nDTW$\uparrow$\\
\midrule
NaVid \citep{navid} & RSS'24 & 7B & S.RGB & 5.47 & 49.1 & 37.4 & 35.9 & 8.41 & 23.8 & 21.2 & --\\
Uni-NaVid \citep{uninavid} & RSS'25 & 7B & S.RGB & 5.58 & 53.3 & 47.0 & 42.7 & 6.24 & 48.7 & 40.9 & --\\
NaVILA \citep{navila} & RSS'25 & 7B & S.RGB & 5.22 & 62.5 & 54.0 & 49.0 & 6.77 & 49.3 & 44.0 & 58.8\\
StreamVLN \citep{stream} & ICRA'26 & 7B & S.RGB & 4.98 & 64.2 & 56.9 & 51.9 & 6.22 & 52.9 & 46.0 & 61.9\\
JanusVLN \citep{janus} & ICLR'26 & 7B & S.RGB & 4.78 & 65.2 & 60.5 & 56.8 & 6.06 & 56.2 & 47.5 & 62.1\\
\midrule
ActiveVLN \citep{activevln} & arXiv'25 & 3B & S.RGB & 5.31 & 58.3 & 50.1 & 43.7 & 5.84 & 50.7 & 41.2 & 58.1\\
\shortstack[l]{SimpleVLN (Qwen2.5-VL,\\3B, before RL)} \citep{simple} & arXiv'26 & 3B & S.RGB & 5.70 & 63.3 & 51.6 & 44.9 & 5.20 & 50.3 & 42.0 & 57.6\\
NaVIDA \citep{navida} & arXiv'26 & 3B & S.RGB & 4.32 & 69.5 & 61.4 & 54.7 & 5.23 & 57.4 & 49.6 & 67.0\\
\midrule
\textbf{DiscVLN (SFT + DAgger)} & Ours & 2.21B & S.RGB, Depth$^{\dagger}$ & 5.97 & 61.0 & 48.6 & 44.0 & 7.16 & 45.7 & 38.8 & 53.0\\
\textbf{DiscVLN (final)} & Ours & 2.21B & S.RGB, Depth$^{\dagger}$ & \textbf{4.95} & 61.8 & \textbf{55.8} & \textbf{50.6} & \textbf{5.93} & \textbf{52.6} & \textbf{44.2} & \textbf{59.8}\\
\bottomrule
\end{tabular*}
\par\smallskip\raggedright\footnotesize S.RGB: single-view RGB. A dash denotes an unreported metric. $^\dagger$DiscVLN scores all 121 chunks from monocular RGB only and reads local depth exclusively inside the low-level feasibility and forward clearance check. On RxR-CE, SR, SPL, and nDTW are computed across all 3,669 episodes without exclusion; NE averages over the 3,570 episodes with finite geodesic distance (excluding 99 officially disconnected start--goal pairs), and nDTW is evaluated against official dense guide trajectories.
\end{table*}

\subsection{Ablation Studies}
\label{sec:ablation}
Table~\ref{tab:ablate} compares primary-only execution ($K=1$) with prefix-compatible caching ($K=4$) for both the supervised and final models. We hold weights fixed within each comparison and use $E=4$ throughout.

\begin{figure*}[t]
\centering
\includegraphics[width=\textwidth]{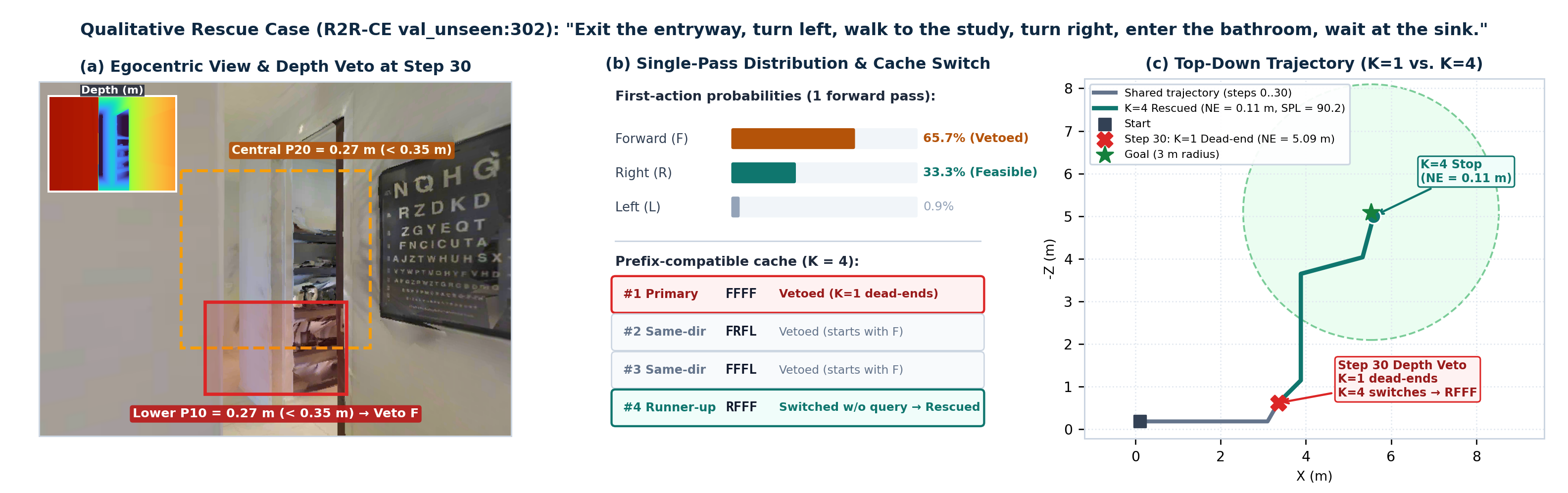}
\caption{Qualitative closed-loop rescue on R2R-CE. (a) First-person RGB view, depth inset, and dual-ROI clearance boxes at step 30 (both below 0.35\,m, vetoing $F$). (b) Single-pass first-action probabilities and prefix-compatible cache ($K=4$): when the primary plan and same-direction backups are vetoed, the controller switches directly to slot 4 (\texttt{RFFF}). (c) Top-down trajectories showing $K=1$ terminating as a dead-end (5.09\,m NE) while $K=4$ clears the obstacle without re-querying and stops accurately at the goal (0.11\,m NE, 90.2 SPL).}
\label{fig:qualitative}
\end{figure*}

\paragraph{Gains and recovery mechanism of prefix-compatible caching.}
As shown in Table~\ref{tab:ablate}, holding weights fixed and expanding the executor from primary-only execution ($K=1$) to our prefix-compatible cache ($K=4$) consistently improves SR (+0.5--1.1 pp) and SPL (+0.5--0.9 pp) across both training stages and benchmarks. Without injecting out-of-distribution turning heuristics, $K=1$ has no action to dispatch once forward clearance fails at the start of a refresh cycle ($|u|=0$), terminating hundreds of high-risk episodes early. In contrast, $K=4$ preserves the runner-up first direction in slot 4, enabling immediate switching whenever depth observations are valid and nearly eliminating such no-feasible-candidate terminations (all 9 remaining cases under \texttt{SFT + DAgger} stem from insufficient depth evidence). Under the final model, $K=4$ triggers branch switching in 27.5\% of episodes and extends the average primitives executed per model call from 3.59 to 3.72. Figure~\ref{fig:qualitative} illustrates a representative case: at a doorway corner (step 30), forward mass is 65.7\% and slots 1--3 are all vetoed by depth ($K=1$ terminates at 5.09\,m NE), whereas $K=4$ switches directly to slot 4 (\texttt{RFFF}) to clear the obstacle and stops 0.11\,m from the goal (90.2 SPL).

\begin{table*}[t]
\centering
\caption{Comparison of model variants and cache capacity $K$ on the full R2R-CE and RxR-CE \texttt{val-unseen} splits (fixed $E=4$). FCR: pooled forward collision rate; Switch: episodes triggering at least one cached branch switch; Dead-Ends: episodes terminated early when no cached candidate passes depth checks (all 9 under SFT+DAgger at $K=4$ stem from insufficient depth evidence); Steps/Call: average primitives per call; Eff.\ Hz: effective frequency on RTX 4090.}
\label{tab:ablate}
\footnotesize\setlength{\tabcolsep}{2.5pt}
\begin{tabular*}{\textwidth}{@{\extracolsep{\fill}}lc cc ccccc@{}}
\toprule
Model & $K$ & R2R (SR$\uparrow$/SPL$\uparrow$) & RxR (SR$\uparrow$/SPL$\uparrow$) & FCR$\downarrow$ & Switch & Dead-Ends$\downarrow$ & Steps/Call$\uparrow$ & Eff.\ Hz$\uparrow$\\
\midrule
DiscVLN (SFT + DAgger) & 1 & 47.7 / 43.4 & 44.6 / 38.1 & 7.09\% & 0.0\% & 388 & 3.50 & 8.71\,Hz\\
DiscVLN (SFT + DAgger) & 4 & 48.6 / 44.0 & 45.7 / 38.8 & 7.53\% & 38.3\% & 9 & 3.67 & 8.90\,Hz\\
DiscVLN (final) & 1 & 54.8 / 49.7 & 52.1 / 43.7 & 5.12\% & 0.0\% & 205 & 3.59 & 8.76\,Hz\\
\textbf{DiscVLN (final)} & \textbf{4} & \textbf{55.8} / \textbf{50.6} & \textbf{52.6} / \textbf{44.2} & 5.49\% & \textbf{27.5\%} & \textbf{0} & \textbf{3.72} & \textbf{9.28\,Hz}\\
\bottomrule
\end{tabular*}
\end{table*}

\paragraph{Inference latency and execution efficiency.}
On a single RTX 4090 GPU using the identical \texttt{Qwen3.5-2B} backbone and 9 frames of $640\times480$ RGB images, Table~\ref{tab:latency} compares inference latency across action prediction paradigms. Even though DiscVLN explicitly enumerates all 121 candidate chunks in its prompt, its single-pass scoring averages \textbf{241.6\,ms}, reducing latency by \textbf{31.0\%} relative to autoregressive greedy decoding (\textbf{350.2\,ms}) and by \textbf{74.8\%} relative to width-4 beam search (\textbf{959.7\,ms}). In full closed-loop evaluation, prefix-compatible caching increases the average motion primitives executed per model call from 3.59 to 3.72, raising the effective primitive execution frequency (including image preprocessing and depth checks) from 8.76\,Hz to \textbf{9.28\,Hz} (Table~\ref{tab:ablate}).

\begin{table}[t]
\centering
\caption{Hardware-matched pure forward latency on a single NVIDIA RTX 4090 (same 2.21B \texttt{Qwen3.5-2B} backbone, full 9-frame $640\times480$ RGB input; 20--30 timed calls after 5 warmup calls; all variants measured via standard forward/\texttt{generate} interfaces without custom shared-prefix KV caching).}
\label{tab:latency}
\scriptsize\setlength{\tabcolsep}{2pt}
\begin{tabular*}{\linewidth}{@{\extracolsep{\fill}}lccc c@{}}
\toprule
Method & Paths & In Tok & Mean/Med/P90 (ms) & Rel.\\
\midrule
\textbf{DiscVLN (1-pass)} & \textbf{121} & 4,693 & \textbf{241.6/241.4/242.1} & \textbf{1.00$\times$}\\
AR Greedy ($K{=}1$) & 1 & 2,780 & 350.2/350.1/351.7 & 1.45$\times$\\
AR Beam ($K{=}4$) & 4 & 2,780$\times$4 & 959.7/958.0/965.1 & 3.97$\times$\\
\bottomrule
\end{tabular*}
\end{table}

\section{Limitations and Conclusion}
\label{sec:conclusion}
We presented \textbf{DiscVLN}, a discriminative multi-trajectory continuous navigation framework built on the native option readout of a 2.21B-parameter multimodal decision model. By jointly scoring 121 valid action chunks over a four-step horizon in a single forward pass, DiscVLN unifies hierarchical prefix supervision, prefix-compatible cached execution ($K=4, E=4$) with local depth checking, and online CPPO reinforcement learning over ordered portfolios under one normalized categorical distribution. This enables efficient closed-loop navigation on unseen R2R-CE and RxR-CE environments without token-by-token autoregressive decoding.

Three limitations remain for future work. First, extending the lookahead horizon beyond four primitives grows a flat chunk vocabulary exponentially, motivating hierarchical or factorized action vocabularies. Second, although DiscVLN already reaches 9.28\,Hz effective closed-loop frequency on a single RTX 4090 and scores all 121 trajectories 1.45$\times$ faster than same-backbone single-path autoregressive decoding, explicitly enumerating 121 option descriptions incurs fixed prefix computation that can be further reduced via static prompt KV caching. Third, the executor's dual-ROI depth check covers only the forward camera field of view and stall recovery uses simulator collision feedback, requiring validation under real-world depth noise and dynamic obstacles before physical deployment.

\end{document}